\documentclass[11pt]{article}
\usepackage[margin=1.05in]{geometry}
\usepackage[T1]{fontenc}
\usepackage[utf8]{inputenc}
\usepackage{lmodern,microtype,amsmath,amssymb,amsthm,booktabs,float,needspace,enumitem,pgfplots}
\usepackage[numbers,sort&compress]{natbib}
\usepackage[colorlinks,allcolors=blue!50!black]{hyperref}
\usepackage[nameinlink,capitalise]{cleveref}
\pgfplotsset{compat=1.16}
\newtheorem{theorem}{Theorem}
\newtheorem{corollary}[theorem]{Corollary}
\newtheorem{lemma}[theorem]{Lemma}
\newtheorem{proposition}[theorem]{Proposition}
\newcommand{\E}{\mathbb E}
\renewcommand{\P}{\mathbb P}
\newcommand{\R}{\mathbb R}
\newcommand{\tr}{\operatorname{tr}}
\newcommand{\ip}[2]{\langle #1,#2\rangle}
\setlist{nosep,leftmargin=*}
\title{\textbf{How Long Can a Delta-Rule Memory\\ Keep a Changing Fact?}}
\author{\c{S}erban Sab\u{a}u}
\date{}
\begin{document}
\maketitle
\begin{abstract}
\noindent Delta-rule layers such as DeltaNet and Gated DeltaNet store facts in one matrix that every token erases a little and rewrites. We ask how long a fact survives there, first when it is left alone and then when it keeps changing, so that each new value is computed from the value just read. \emph{Left alone:} if no write erases more than what is stored at its key, the mean half-life of what a head writes is at most about $0.69\,d/b$ tokens for independent, identically distributed tokens, for key dimension $d$ and mean write strength $b$, whatever the keys and the keep gate; for dependent tokens in stationary text we show $4d/b$. The mean per-token update, with no fitted number, ranks the half-lives of the heads within each of five public checkpoints with rank correlation $0.898$ to $0.993$. Without a keep gate this is far better than write strength alone; with a gate, the gate alone ranks almost as well. All our preset thresholds are met on one of the five. \emph{Changing:} a value copied from read to write collects the interference of every read, and we give the exact number of changes it is guaranteed to survive when read strength and interference are bounded. A value snapped to the nearest valid value at each change survives any number of changes if every read error stays below a threshold. In an idealised memory with a fresh random address for every read, copying needs width linear in the number of reads, while for snapping logarithmic width is enough. On a published state-tracking task, a small trained Gated DeltaProduct memory fails after about $2000$ to $2500$ updates even with longer training texts. Correcting the value at each step carries it to $16000$ updates, the longest we tried, in nine of ten models with learned codes and in six with a nonlinear network. On a Gated DeltaNet memory neither the unmodified memory nor the codes learn the task, while the network lasts in all ten.
\end{abstract}

\section{Introduction}
Linear-attention layers with a delta rule \citep{Schlag21,Yang24,GDN} keep key--value facts in a matrix of fixed size. They are fast because the memory never grows, and they forget for the same reason. Two questions decide whether such a memory can follow a long document.

\textbf{How long does a fact last if nobody touches it?} A simple estimate of a head's lifetime uses its keep gate alone, as \citet{STEPQuant} do to assign precision, while noting that the delta rule erases as well. That erasure can dominate: in five layers of a 27B model, a small error put into the memory falls to $1/e$ within $80$ to $1382$ steps, where the gates suggest $1.9$K to $62$K \citep[appendix]{Kozyrev26}.

\textbf{How long does it last if it keeps changing?} ``Ann's exam is in May. It moves by two months. Bob's exam is in Ann's month.'' Each new value depends on a value that exists only in the memory, so it must be read, changed and written back. Any error in the read is written back too.

The two questions are linked: the decay of an untouched fact is the strength of one link in a chain of changes.
\needspace{8\baselineskip}
\paragraph{Contributions.} The paper makes three.\nopagebreak
\begin{enumerate}[label=\arabic*.]
\item \textbf{A bound on how long a head remembers} (\cref{thm:forget,prop:dep}). If no write erases more than what is stored at its key, the mean half-life of what a head writes is at most $\lceil0.694\,d/b\rceil$ tokens for independent, identically distributed tokens, and at most about $4d/b$ for dependent tokens in stationary text. Both hold for every key distribution, and when write strength and keep gate depend on the token.
\item \textbf{A test on public heads} (\cref{tab:public}). With no fitted number, the mean update ranks the measured half-lives of the 864 heads of five public checkpoints with rank correlation $0.898$ to $0.993$ within each checkpoint. On the two DeltaNets this is far better than write strength alone ($0.787$ and $0.501$). On the three Gated DeltaNets the gate alone ranks almost as well, and the law adds the right length. All our preset thresholds are met on one checkpoint and some of them on the other four.
\item \textbf{A count of changes, copied against snapped} (\cref{thm:chain,thm:width}). For bounded interference we give the exact number of reads that a copied value is guaranteed to survive when the memory also fades. In an idealised memory with a fresh random address for every read, no fading and a fixed amount of other content, we prove that copying needs width linear in the number of reads, while for snapping to the given list of values logarithmic width is enough. A small trained memory on a published task shows the contrast between copying and correcting (\cref{sec:trained}).
\end{enumerate}
\paragraph{What is not new.} The mean recursion behind item 1 is classical, and \citet{Hartl26} already apply it to DeltaNet; the bound for dependent tokens averages a budget argument of \citet{Hu26}. That exact affine updates cannot shrink their own errors is due to \citet{Chung26}; \citet{Brandoit26} prove that, under bounded errors, affine updates can track at every length only states fixed by a bounded number of recent inputs. That a state restored at every step can be tracked for ever is also known \citep{Brandoit26,vonNeumann56}. Discretising a recurrent state is more than thirty years old \citep{Zeng93,Das93}, and cleaning each read of a memory of many items is standard in vector-symbolic computing \citep{Kleyko22}. \Cref{sec:related} says, paper by paper, what we add.

\section{Setup}\label{sec:setup}
One head holds a memory $S_t\in\R^{d_v\times d}$. Token $t$ brings a key $k_t$, a value $v_t$, a write strength $\beta_t\ge0$ and a keep gate $\alpha_t\in(0,1]$:
\begin{equation}\label{eq:mem}
S_t=S_{t-1}A_t+\beta_tv_tk_t^\top,\qquad A_t=\alpha_t\,(I-\beta_tk_tk_t^\top).
\end{equation}
DeltaNet has $\alpha_t=1$. A read at address $r$ returns $S_tr$. Let
\[ \bar A=\E[A_t],\qquad G=\E[\beta_tk_tk_t^\top],\qquad b=\tr G=\E[\beta_t\|k_t\|^2],\qquad \rho=\operatorname{rank}G\le d . \]
$\bar A$ is the average update, $G$ the average erasure, and $b$ the average write strength.

\section{A fact left alone}\label{sec:forget}
If token $s$ writes $\beta_sv_sk_s^\top$ and its own key reads $g$ tokens later, the value comes back multiplied by $\phi_s(g)=k_s^\top A_{s+1}\cdots A_{s+g}k_s/\|k_s\|^2$ relative to a read at once. Let $F(g)=\E[\beta_s\|k_s\|^2\phi_s(g)]/b$ be its average over what the head writes, weighted by write strength. The half-life is the first integer $g$ with $F(g)\le\frac12$.

\begin{theorem}[Forgetting law]\label{thm:forget}
Let the triples $(\alpha_t,\beta_t,k_t)$ be independent and identically distributed over tokens, with any dependence inside a triple, and let $0<b<\infty$. The values are arbitrary.
\begin{enumerate}[label=(\alph*)]
\item $F(g)=\tr(G\bar A^g)/\tr G$. A given link, written at $k$ and read at $r$, has mean strength $k^\top\bar A^gr$.
\item If $\beta_t\|k_t\|^2\le1$, then $F(g)\le(1-b/\rho)^g$ for every integer $0\le g\le\rho/b$.
\item Under the same condition $F$ never increases, and its half-life is at most $\lceil\rho\ln2/b\rceil\le\lceil0.694\,d/b\rceil$ tokens.
\end{enumerate}
\end{theorem}
The proof is in \cref{app:forget}. In words: a head that writes with mean strength $b$ into $d$ key dimensions cannot, on average, keep half of what it writes for longer than about $0.69\,d/b$ tokens. A cleverer choice of keys cannot beat this; with even erasure and no gate loss the bound is nearly reached when $b\ll d$. A longer memory must be bought by writing less or by more key dimensions. The bound is on an average: a fact stored off the busy directions can last longer. The public layers we test meet $\beta_t\|k_t\|^2\le1$ by construction. 

Real tokens are not independent. The law therefore needs the test in \cref{sec:public}, and the bound has a weaker form that allows any dependence.
\begin{proposition}[Dependent tokens]\label{prop:dep}
Let the sequence of triples $(\alpha_t,\beta_t,k_t)$ be stationary, with any dependence between tokens, and let $\beta_t\|k_t\|^2\le1$ and $b>0$. Then $F(g)\le\sqrt{d/(b(g+1))}$ for every $g\ge0$. In particular $F(g)\le\tfrac12$ for all $g\ge4d/b-1$.
\end{proposition}
The proof averages over a stationary text the budget argument by which \citet{Hu26} bound the number of readable writes.

\section{A fact that changes}\label{sec:chain}
\paragraph{The chain.} Values are codes from a finite set $C\subset\R^{d_v}$ of unit vectors with smallest distance $D$. A first value $x_0$ is written. Each change $j$ reads the current value, applies a map $R_j$ that is orthogonal and permutes $C$ (``two months later''), and writes the result, possibly under another name. After $N-1$ changes, read $N$ gives the answer. The true value at read $j$ is $y_j=R_{j-1}\cdots R_1x_0$. We assume that a read reaches the chain only through its last write $w_{j-1}$, with $w_0=x_0$:
\begin{equation}\label{eq:link}
p_j=a_jw_{j-1}+e_j ,\qquad a_j>0 .
\end{equation}
The link strength $a_j$ is what \cref{thm:forget} describes: it is what is left of the last write. The crosstalk $e_j$ is what other facts add to the read; it does not depend on the chain. We compare two ways of writing back:
\[ \textbf{copy: } w_j=R_jp_j, \qquad\qquad \textbf{clean: } w_j=R_j\,\mathrm{snap}(p_j),\quad \mathrm{snap}(p)=\arg\max_{c\in C}\ip cp . \]
The answer is $\mathrm{snap}(p_N)$ in both cases, and a tie counts as an error. Write $P_j=a_1\cdots a_j$.

\begin{theorem}[How many changes a value survives]\label{thm:chain}
\begin{enumerate}[label=(\alph*)]
\item \emph{Copy.} $p_N=P_N\,(y_N+E)$ with $E=\sum_{j=1}^NR_{N-1}\cdots R_j\,e_j/P_j$. The answer is right if $\sum_j\|e_j\|/P_j<D/2$.
\item \emph{Clean.} If $\|e_j\|<a_jD/2$ at every read, every answer is right, for any number of changes.
\item \emph{Exact counts.} Suppose only $a_j\ge a$ and $\|e_j\|\le\varepsilon$ are known, with $0<a\le1$ and $\varepsilon>0$. Copying is right in all such cases if and only if $N<\Lambda$, where
\[ \Lambda=\frac{\ln\!\big(1+D(1-a)/(2\varepsilon)\big)}{\ln(1/a)}\ \ (a<1),\qquad \Lambda=\frac{D}{2\varepsilon}\ \ (a=1). \]
Cleaning is right in all such cases and for all $N$ if and only if $\varepsilon<aD/2$; otherwise it can fail at the first read.
\end{enumerate}
\end{theorem}
For $a=1$ the count $D/(2\varepsilon)$ has the form of the horizon estimate of \citet{Chung26}, margin over drift; part (c) adds fading and shows that the count is exact. When $\|e_j\|/a_j$ stays below one bound smaller than $D/2$, part (b) is an instance of the cell condition of \citet{Brandoit26}, applied to the reads divided by their strengths. $N$ reads mean $N-1$ changes, so copying is guaranteed for $\lceil\Lambda\rceil-2$ changes (if $\Lambda>1$) and no more. Two remarks. First, fading alone does no harm: with $e_j=0$ both ways are always right, however small $P_N$ is. Fading hurts because the crosstalk of read $j$ is divided by the strength that is left. Second, cleaning is no cure for a bad read. When single reads fail often, a wrong value is written back at full strength, and copying can then do better.

\begin{corollary}[The two questions meet]\label{cor:meet}
Fix the addresses of the chain: write $j-1$ at unit key $\kappa_{j-1}$, read $j$ at $r_j$, with $g_j$ unrelated tokens in between, independent and distributed as in \cref{thm:forget}. Then a copied chain has mean remaining strength $\E[P_N]=\prod_{j=1}^N\kappa_{j-1}^\top\bar A^{g_j}r_j$.
\end{corollary}
So forgetting is applied again at every change of a copied value. This is a statement about signal strength, not about accuracy.

\paragraph{What it costs in width.} Now let the memory hold other content $M\in\R^{d_v\times d}$ and let every read of the chain use a fresh random address. For a unit vector $u$ along the difference of two codes put $s(u)=\|M^\top u\|$, with largest and smallest values $s_{\max}\ge s_{\min}>0$ over all such $u$. For random facts at random addresses $s^2$ grows in proportion to the number of stored facts. Let $K=|C|$.

\begin{figure}[htbp]\centering
\begin{tikzpicture}
\begin{axis}[width=0.72\textwidth,height=5.4cm,xmode=log,ymode=log,log basis x=2,log basis y=2,
xlabel={number of reads $N$},ylabel={width $d$ needed},xmin=0.9,xmax=300,ymin=18,ymax=420,
legend style={at={(0.98,0.06)},anchor=south east,draw=none,fill=none,font=\small},grid=major,grid style={gray!20},label style={font=\small},tick label style={font=\small}]
\addplot[very thick,red!75!black,mark=square*] coordinates {(1,24)(2,42)(4,80)(8,168)(16,311)};
\addplot[very thick,blue!70!black,mark=*] coordinates {(1,24)(2,30)(4,39)(8,46)(16,56)(32,64)(64,80)(128,86)(256,101)};
\legend{copy,clean}
\end{axis}
\end{tikzpicture}
\caption{Simulation of the write rule, nothing trained: width at which 90\% of the answers are right, interpolated between tested widths. 16 names at fixed random addresses, 8 values, 8 unrelated writes per change, $\alpha=1$, full erase. The clean chain is given the exact list of values. An illustration of \cref{thm:width}, not evidence about trained models.}\label{fig:width}
\end{figure}
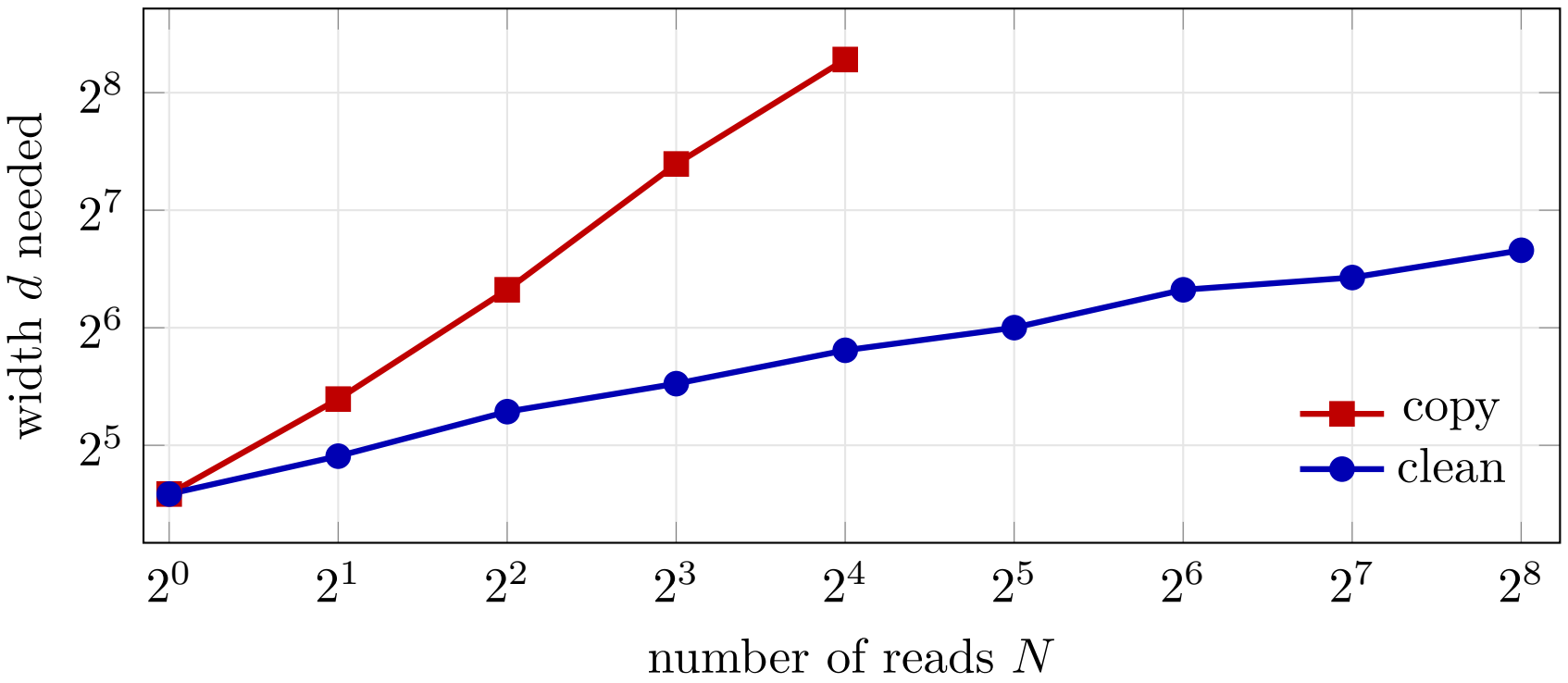

\begin{theorem}[Width against number of reads]\label{thm:width}
In \eqref{eq:link} let $a_j=1$ and $e_j=Mr_j$, with $r_1,\dots,r_N$ independent, uniform on the unit sphere of $\R^d$ and independent of $M$, $x_0$ and the maps $R_j$.
\begin{enumerate}[label=(\alph*)]
\item \emph{Copy, enough.} The answer is wrong with probability at most $p$ if $d\ge\dfrac{8s_{\max}^2}{D^2}\,N\ln\dfrac{K-1}p$.
\item \emph{Copy, needed.} Let $D_1$ be the distance from the answer to its nearest other code. If $d\le0.8\,s_{\min}^2N/D_1^2$, the answer is wrong with probability above $0.1$.
\item \emph{Clean, enough.} All $N$ reads are right with probability at least $1-p$ if $d\ge\dfrac{8s_{\max}^2}{D^2}\,\ln\dfrac{(K-1)N}p$.
\end{enumerate}
\end{theorem}
So to be right 90\% of the time, copying needs width proportional to the number of reads; for cleaning, width proportional to the logarithm is enough. If the addresses can be chosen and there are at most $d$ facts, orthogonal addresses remove all crosstalk and neither way needs extra width. The theorem describes a memory whose addresses cannot be arranged in advance. It also hands the clean chain the exact list of values, which a trained model must learn. \Cref{fig:width} shows the actual write rule \eqref{eq:mem}, which the theorem does not cover: the clean width still grows far more slowly than $N$ (fitted slope about $0.26$ on log axes), but in this setting a power law fits the points better than a logarithm.

\section{Evidence}
\subsection{The forgetting law on public checkpoints}\label{sec:public}
For each head we measure how fast the memory content of a 16-token span decays on WikiText-103 test text \citep{Merity17}. We predict it with $\tr(C\bar A^g)$, where $\bar A$ and the content $C=G/\tr G$ come from validation text. Nothing is fitted. The thresholds were fixed before the runs: rank correlation at least $0.9$, at least $0.1$ above the best single number (gate only, write strength only, or the two together), and a median error, in either direction, of at most a factor $\sqrt2$. They were written for a prediction that takes the content $C$ from the test text; with it the rank correlations are $0.989$ to $0.998$, and both DeltaNet models meet all thresholds. We report the stricter version, with $C$ from validation text. It became our main prediction only after these runs, and with it only DeltaNet 340M meets all thresholds. \Cref{app:exp} names the checkpoints.

\begin{table}[ht]\centering\small
\caption{Rank correlation over heads between predicted and measured half-life. Half-life: measured median, in tokens. ``One number'': the best of the gate alone, the write strength alone and the two together. Predicted\,/\,measured: median ratio, in which errors of opposite sign cancel. $^*$Misses both the rank and the error part of the rule (median error a factor $1.65$); the three gated models miss the lead of $0.1$.}\label{tab:public}
\setlength{\tabcolsep}{4pt}
\begin{tabular}{@{}lcccccc@{}}\toprule
checkpoint & heads & half-life & law & one number & predicted\,/\,measured & thresholds\\\midrule
DeltaNet 340M & 192 & 13.8 & \textbf{0.953} & 0.787 & 0.96 & pass\\
DeltaNet 1.3B & 384 & 15.6 & \textbf{0.898} & 0.501 & 1.43 & mixed$^*$\\
Gated DeltaNet 340M (a) & 96 & 4.1 & \textbf{0.993} & 0.958 & 1.06 & mixed\\
Gated DeltaNet 340M (b) & 96 & 1.8 & 0.961 & 0.961 & 0.99 & mixed\\
Gated DeltaNet 1.3B & 96 & 3.6 & \textbf{0.951} & 0.942 & 1.03 & mixed\\\bottomrule
\end{tabular}
\end{table}
Without a gate the keys matter: the law is far ahead of the write strength alone. With a gate, the gate already ranks the heads almost as well, and what the law adds is the length of the half-life; the half-life read off the gate alone, $\ln2/(-\ln\E[\alpha_t])$, is $1.5$ to $1.8$ times too long in the median. A one-step version, $\tr(C\bar A)^g$, ranks the heads about as well as the full curve, and on DeltaNet 1.3B it would meet the rule that the full curve misses ($0.907$, median error a factor $1.32$). What we measure is the overlap of the memory with the original content. The size of what is left decays more slowly: on the two DeltaNet models the predicted half-life is $0.57$ and $0.39$ of the measured half-life of the norm, even with the content taken from the test text. None of this tests what the model answers.

The bound of \cref{thm:forget}(c) is about single written tokens, weighted by write strength, not about the 16-token spans of \cref{tab:public}. Measured that way it holds in 574 of the 576 DeltaNet heads, where it is loose, by 14 to 34 times in the median head. It holds in all 288 gated heads, but there it says little (94 to 163 times too long in the median head), because the gate does most of the forgetting. Two heads of DeltaNet 1.3B exceed it, by factors of $1.29$ and $1.65$, which can happen because real tokens are not independent; both stay well below the bound of \cref{prop:dep}.

\subsection{Copying and snapping in a trained memory}\label{sec:trained}
On the running-product task of \citet{Chung26}, in a small one-layer version, a Gated DeltaProduct memory \citep{Siems25} trained on up to 60 updates falls to a median accuracy of $0.20$ at updates 901--1000 (chance $1/6$, ten models). Snapping the whole memory to a learned code book gives $1.00$ on all ten, and so does an ordinary nonlinear network that reads the value back. In a second set of ten models per kind, tuned settings bring the unmodified memory to $0.45$. Training it on four times longer texts brings it to $1.00$, but this only delays the failure: accuracy falls below $0.90$ after about $2050$ updates in the median, and after about $2500$ with twice the training steps as well. The snapped memory, still trained on up to 60 updates, stayed above $0.90$ up to $16{,}000$ updates, the longest we tried, in 9 models (the tenth did not learn the task), and the network in 6.

The codes are not a general remedy. On a Gated DeltaNet memory neither the unmodified memory ($0.17$ at updates 901--1000) nor the codes ($0.33$) learned the task, while the nonlinear network stayed above $0.90$ up to $16{,}000$ updates in all ten models.

Longer training moves the point of failure, and correcting the value at each step can move it beyond the longest length we tried, as \cref{thm:chain} suggests. The task has one state, so this is the setting of \citet{Brandoit26}, not a test of a memory that holds many facts.

\section{Related work}\label{sec:related}
We cite the work that each of our claims rests on or could be confused with, and say where the difference lies. \Cref{tab:prior} is the short version.

\paragraph{How fast does a delta-rule memory forget?}
For online least squares, the mean of the memory is multiplied by a fixed matrix at every step; this is textbook material \citep{Widrow76}, and \cref{thm:forget}(a) is that recursion. The closest modern result is by \citet{Hartl26}. They propose a different update rule and, to compare, derive how DeltaNet retains its initial memory: with $N=I-\beta\,\E[kk^\top]$, they bound what is left after $g$ steps for any memory, average it over a uniformly random one, $\tr(N^g)/d$, and read off a horizon from the smallest eigenvalue. They state this for a constant write strength and remark that their steady-state results carry over to random strengths through $\E[\beta kk^\top]$. We take over the recursion and add three things: a keep gate that may depend on the same token as the key and the strength; an average weighted by what the head really writes, not over random memories; and, made possible by this weighting, a half-life bound that needs only $d$ and $b$, not the spectrum. We also test the predicted half-lives on trained public heads.

\citet{Hu26} ask a neighbouring question: how many facts can be read back at a fixed margin $\gamma$? They prove that fewer than $4d/\gamma^2$ writes can, for arbitrary unit keys and write strengths in $[0,1]$, and show that repeated edits of other facts erase an untouched one when the edited keys span the key space. For uniformly random keys they also bound the probability that an untouched fact stays readable, which falls exponentially in the number of writes per key dimension, and they measure, without predicting it, how much the heads of one public model retain. Their count holds for every sequence. Averaged over a stationary text, the budget behind it also bounds a half-life; this is our \cref{prop:dep}, with $4d/b$ and no independence. For independent tokens \cref{thm:forget} gives the sharper $0.69\,d/b$.

We cite two measurements because they show why the gate alone is not enough. \citet{Kozyrev26} report that small errors in the memory of a 27B model fade far faster than its gates suggest, and explain it by the erasure in the delta rule. \citet{STEPQuant} estimate the lifetime of heads from the gate, in order to assign precision, and call this an approximation. \Cref{thm:forget} puts gate and erasure into one matrix.

\paragraph{Why do errors pile up when a value is copied?}
\citet{Chung26} prove that an affine update which reproduces every state exactly cannot shrink errors between states. They estimate the horizon as margin over drift, and show on the group $S_3$ that the measured time at which the states stop being separable correlates with the length at which trained models fail. This is the principle behind our copied chain. \Cref{thm:chain} works it out for a memory whose reads also fade, where errors made late in the chain are weighted up, and gives the exact count instead of a scale. \Cref{thm:width} translates it into memory width. For a single read from a superposition of many random items, the width needed is known \citep{Frady17}; we ask how it grows with the number of reads in a chain.

\paragraph{What does snapping fix, and who did it first?}
That a noisy value survives any number of steps if it is restored at each one is the principle of reliable computation from noisy parts \citep{vonNeumann56}. In recurrent networks, \citet{Zeng93} learn discretised states that generalise better to longer strings, \citet{Das93} cluster the hidden state during training to learn finite-state machines, \citet{Mozer18} clean it with a trained attractor network, and \citet{Wang19} move it towards learned centroids and observe less drift. In vector-symbolic computing, where one memory superposes many items, cleaning each read is standard; \citet{Kleyko22} note that repeated reads without it need a width that grows very fast, and that cleaning after every step reduces the crosstalk. There the codes are given and nothing is trained. A learned code book is the device of \citet{VQVAE}. We claim none of these ideas.

The closest work is by \citet{Brandoit26}. They characterise exactly when a recurrent network tracks a finite-state machine at every length under bounded errors, prove that affine updates can do so only for machines whose state is fixed by a bounded number of recent inputs, and build a layer that snaps its state and still trains in parallel. The safe case of \cref{thm:chain}(b) is an instance of their condition. Each of their heads holds one discrete state, and so does the trained memory of \cref{sec:trained}, where we claim nothing beyond their work except the comparison with longer training. What we add is the case in which many facts share one matrix and disturb each other: for an idealised memory, \cref{thm:width} shows that the width must grow linearly with the number of reads without snapping, while logarithmic growth is enough with it.

\paragraph{Other ways to correct a read.}
A nonlinear network between read and write can also correct errors. \citet{Irie21} feed the previous read, through a $\tanh$ and a linear map, into the next delta-rule write, and \citet{Mishra26} report that a nonlinear matrix-valued memory tracks permutations up to four times its training length. This is why \cref{sec:trained} includes a nonlinear network and why we do not claim that codes are the only cure.

\begin{table}[H]\centering\small
\caption{What was known and what we add.}\label{tab:prior}
\begin{tabular}{@{}p{0.19\textwidth}p{0.37\textwidth}p{0.37\textwidth}@{}}\toprule
question & closest earlier result & added here\\\midrule
time until forgetting & retention of DeltaNet's initial memory, for each memory and averaged over random ones \citep{Hartl26}; number of readable writes, and survival of an untouched fact for random keys \citep{Hu26} & token-dependent gates, average over what is written, half-life bounds from $d$ and $b$, test of predicted half-lives on 864 public heads\\\addlinespace
life of a copied value & exact affine updates cannot shrink errors; horizon $\approx$ margin over drift \citep{Chung26} & exact guaranteed count with fading; width linear in the number of reads for random addresses\\\addlinespace
life of a snapped value & exact condition for tracking at every length \citep{Brandoit26}; cleaning reduces crosstalk in repeated reads \citep{Kleyko22} & proof that logarithmic width is enough for random addresses, against linear for copying\\\bottomrule
\end{tabular}
\end{table}

\section{Limits}
\begin{itemize}
\item \textbf{Many facts.} \Cref{thm:width} is about an idealised memory. We have not shown that snapping helps a trained memory that holds many facts: in our preliminary tests all memories shared a limit on their size, which turned out to favour the codes, so we claim no gain there. No language model has been shown to follow long chains better.
\item \textbf{Theory against trained models.} The theorems on chains treat one head and a chain that reads only its last write. Trained layers use several heads and several routes.
\item \textbf{Cost.} Snapping a value before it is written back gives up the standard parallel form of these layers. \citet{Brandoit26} keep a parallel form, for heads that each hold one discrete state.
\item \textbf{Retention is not recall.} The law says what is still stored. We have not shown that a longer half-life makes a model answer better.
\end{itemize}

\section*{Use of AI tools}
AI tools were used extensively in this work: to work out and check proofs, to write and run the code and the experiments, to search the literature, and to draft and edit the text. \Cref{app:ai} says which results a second AI model checked. The author takes full responsibility for the content.

\appendix
\section{Proofs}
\subsection{\texorpdfstring{\Cref{thm:forget}}{Theorem 1}}\label{app:forget}
\textbf{(a)} Token $s$ is independent of the later updates, whose product has mean $\bar A^g$. So \[\E[\beta_sk_s^\top A_{s+1}\cdots A_{s+g}k_s]=\E[\beta_sk_s^\top\bar A^gk_s]=\tr(G\bar A^g);\] divide by $b$. The same step gives $k^\top\bar A^gr$ for fixed $k,r$.

\textbf{(b)} \emph{Step 1: the matrices.} $\bar A$ is symmetric. As $\beta_t\|k_t\|^2\le1$, each $I-\beta_tk_tk_t^\top\succeq0$, hence $\bar A\succeq0$ and $I-G-\bar A=\E[(1-\alpha_t)(I-\beta_tk_tk_t^\top)]\succeq0$. So $0\preceq\bar A\preceq I-G$, and $b\le\rho$. If $Gx=0$ then $\beta_tk_t^\top x=0$ almost surely, so $\bar Ax=\E[\alpha_t]x$. Thus $\bar A$ maps $\ker G$, and therefore also $V=(\ker G)^\perp$, into itself.

If $b=\rho$, then all $\gamma_i$ below equal $1$, all $\lambda_i$ vanish and $\tr(G\bar A^g)=0$ for $g>0$, so let $b<\rho$.

\emph{Step 2: a tangent line.} Let $g\ge1$ be real, $0<m<1$, $m\le1/g$ and $\varphi(x)=x(1-x)^g$ on $[0,1]$, and let $\ell$ be the tangent of $\varphi$ at $m$. We show $\varphi\le\ell$ on $[0,1]$. As $\varphi''(x)=g(1-x)^{g-2}((g+1)x-2)$, $\varphi$ is concave on $[0,c]$ and convex on $[c,1]$ with $c=2/(g+1)\ge1/g\ge m$. So $\varphi\le\ell$ on $[0,c]$. On $[c,1]$, $\varphi$ lies below its chord; at the right end $\varphi(1)=0\le(1-m)^g(1-gm)=\ell(1)$ and at the left end $\varphi(c)\le\ell(c)$, so the chord lies below $\ell$. For $0<g<1$, $\varphi$ is concave on $[0,1]$ and the claim is immediate.

\emph{Step 3: the sum.} Take an orthonormal eigenbasis $u_1,\dots,u_\rho$ of $\bar A$ on $V$, with eigenvalues $\lambda_i$, and $\gamma_i=u_i^\top Gu_i\ge0$. Then $\sum_i\gamma_i=b$ and $0\le\lambda_i\le1-\gamma_i$ by step 1. For real $0<g\le\rho/b$ and $m=b/\rho\le1/g$,
\[ \tr(G\bar A^g)=\sum_{i\le\rho}\gamma_i\lambda_i^g\le\sum_{i\le\rho}\varphi(\gamma_i)\le\sum_{i\le\rho}\ell(\gamma_i)=\rho\,\varphi(m)=b\,(1-b/\rho)^g . \]
The case $g=0$ is trivial.

\textbf{(c)} All $\lambda_i\in[0,1]$, so $\sum_i\gamma_i\lambda_i^g$ does not increase in $g$. At the real number $g^*=\rho\ln2/b\le\rho/b$ step 3 gives $\tr(G\bar A^{g^*})/b\le(1-b/\rho)^{g^*}\le e^{-\ln2}=\tfrac12$. Hence $F(\lceil g^*\rceil)\le\frac12$, and $\rho\le d$. \qed

\subsection{\texorpdfstring{\Cref{prop:dep}}{Proposition 2}}
Fix a time $T$ and put $X_T=I$ and $X_{s-1}=A_sX_s$, so $X_s=A_{s+1}\cdots A_T$. As $\alpha_s\le1$ and $\beta_s\|k_s\|^2\le1$,
\[ \|X_{s-1}\|_F^2\le\|(I-\beta_sk_sk_s^\top)X_s\|_F^2=\|X_s\|_F^2-\beta_s(2-\beta_s\|k_s\|^2)\|k_s^\top X_s\|^2\le\|X_s\|_F^2-\beta_s\|k_s^\top X_s\|^2 . \]
Summing over $s=T-g,\dots,T$ gives $\sum_s\beta_s\|k_s^\top X_s\|^2\le\|I\|_F^2=d$; this is the budget of \citet{Hu26}. By stationarity the mean of the term with $s=T-h$ is $q_h=\E[\beta_s\|k_s^\top A_{s+1}\cdots A_{s+h}\|^2]$ for any $s$, so $q_0+\dots+q_g\le d$. Every $A_t$ has norm at most one, so $q_h$ does not increase in $h$ and $q_g\le d/(g+1)$. By Cauchy--Schwarz, twice,
\[ bF(g)=\E[\beta_sk_s^\top A_{s+1}\cdots A_{s+g}k_s]\le\E\big[\sqrt{\beta_s}\|k_s^\top A_{s+1}\cdots A_{s+g}\|\cdot\sqrt{\beta_s}\|k_s\|\big]\le\sqrt{q_g\,b}. \]
Divide by $b$. \qed

\subsection{\texorpdfstring{\Cref{thm:chain,cor:meet}}{Theorem 3 and Corollary 4}}
\textbf{(a)} Put $p_0=x_0$, $R_0=I$, $P_0=1$, $y_0=x_0$, and $\epsilon_j=p_j/P_j-y_j$, so $\epsilon_0=0$. For a copied chain \eqref{eq:link} reads $p_j=a_jR_{j-1}p_{j-1}+e_j$. Dividing by $P_j$ and using $y_j=R_{j-1}y_{j-1}$ gives $\epsilon_j=R_{j-1}\epsilon_{j-1}+e_j/P_j$, and unrolling gives $E=\epsilon_N$. The $R_i$ are orthogonal, so $\|E\|\le\sum_j\|e_j\|/P_j$. For a code $c\ne y_N$ of equal length, $\ip{y_N-c}{y_N}=\|y_N-c\|^2/2$. If $\|E\|<D/2$ then
\[ \ip{y_N-c}{y_N+E}\ge\tfrac12\|y_N-c\|^2-\|y_N-c\|\,\|E\|>0 , \]
and since $P_N>0$ the snap is right.

\textbf{(b)} By induction: if all earlier snaps are right, $w_{j-1}=y_j$ and $p_j=a_jy_j+e_j$. The computation above with $\|e_j\|/a_j<D/2$ shows that this snap is right.

\textbf{(c)} \emph{Copy, enough.} $P_j\ge a^j$, so $\sum_j\|e_j\|/P_j\le\varepsilon\sum_{j=1}^Na^{-j}$, which is below $D/2$ exactly when $N<\Lambda$. \emph{Copy, needed.} Take codes $x,c$ at distance $D$, $q=(x-c)/D$, all $R_j=I$, $a_j=a$, $e_j=-\varepsilon q$. Then $\ip{x-c}{x+E}=\frac{D^2}2-D\varepsilon\sum_{j\le N}a^{-j}\le0$ when $N\ge\Lambda$, and $c$ wins or ties. \emph{Clean.} If $\varepsilon<aD/2$ use (b). If not, the same example gives $\ip{x-c}{ax-\varepsilon q}=aD^2/2-\varepsilon D\le0$ at the first read. The example is a real memory: store $x$ at one address, $-\lambda q$ at an orthogonal address $h$, and read at $a$ times the first address plus $(\varepsilon/\lambda)h$; $\lambda$ can be chosen so large that the read address has length at most one if $a<1$.

\textbf{\Cref{cor:meet}.} After the write at unit key $\kappa_{j-1}$, the $g_j$ unrelated tokens multiply $w_{j-1}\kappa_{j-1}^\top$ by their updates, so $a_j=\kappa_{j-1}^\top A\cdots A\,r_j$ over the tokens of gap $j$. Its mean is $\kappa_{j-1}^\top\bar A^{g_j}r_j$. The gaps contain different tokens, so the $a_j$ are independent and the mean of the product is the product of the means. (Here $P_N$ is defined as the product, without the sign condition in \eqref{eq:link}.) \qed

\subsection{\texorpdfstring{\Cref{thm:width}}{Theorem 5}}
\begin{lemma}\label{lem:sphere}
Let $r$ be uniform on the unit sphere of $\R^d$ and $z\in\R^d$. Then $\E e^{\lambda\ip zr}\le e^{\lambda^2\|z\|^2/(2d)}$ for all $\lambda\in\R$, $\E\ip zr^2=\|z\|^2/d$ and $\E\ip zr^4\le3(\|z\|^2/d)^2$.
\end{lemma}
\begin{proof}
Let $\|z\|=1$. Odd moments vanish, and $\E\ip zr^{2m}=\prod_{i<m}\frac{1+2i}{d+2i}\le\frac{(2m-1)!!}{d^m}$, the moment of a Gaussian with variance $1/d$. Compare the power series term by term; $m=1,2$ give the rest.
\end{proof}
\textbf{(a)} Fix $M$, $x_0$ and the maps. Let $c\ne y_N$, $u=(y_N-c)/\|y_N-c\|$ and $u_j=(R_{N-1}\cdots R_j)^\top u$, again a unit vector along a code difference because the maps permute $C$. By \cref{thm:chain}(a) with $P_j=1$, $c$ wins or ties exactly when $T:=\sum_j\ip{M^\top u_j}{r_j}\le-\|y_N-c\|/2$. By \cref{lem:sphere} and independence $\E e^{-\lambda T}\le e^{\lambda^2V/2}$ with $V=\frac1d\sum_js(u_j)^2\le Ns_{\max}^2/d$. So this has probability at most $e^{-\|y_N-c\|^2/(8V)}\le e^{-dD^2/(8Ns_{\max}^2)}$. Sum over the $K-1$ competitors.

\textbf{(b)} Let $c$ be a nearest other code, at distance $D_1$. $T$ is a sum of independent symmetric terms with total variance $V\ge Ns_{\min}^2/d\ge D_1^2/0.8$. By \cref{lem:sphere}, $\E T^4\le3V^2$. The Paley--Zygmund inequality gives $\P(T^2\ge V/5)\ge(4/5)^2V^2/\E T^4\ge0.213$, and by symmetry $\P(T\le-\sqrt{V/5})\ge0.106$. As $\sqrt{V/5}\ge D_1/2$, $c$ wins or ties on this event.

\textbf{(c)} While all snaps are right, $p_j=y_j+Mr_j$. By the bound in (a) with a single term, read $j$ fails with probability at most $(K-1)e^{-dD^2/(8s_{\max}^2)}$. Sum over the $N$ reads. \qed

\section{Experimental details}\label{app:exp}
\textbf{Public checkpoints} (\cref{tab:public}), from the Hugging Face hub, with revision:
\begin{itemize}
\item DeltaNet 340M: \nolinkurl{m-a-p/340M-20B-DeltaNet-pure} (\texttt{4edf2991})
\item DeltaNet 1.3B: \nolinkurl{fla-hub/delta_net-1.3B-100B} (\texttt{b4dcbbaf})
\item Gated DeltaNet 340M (a): \nolinkurl{linear-moe-hub/Gated-Deltanet-340M} (\texttt{c83bdada})
\item Gated DeltaNet 340M (b): \nolinkurl{m-a-p/340M-20B-GatedDeltaNet-pure-baseline} (\texttt{14661a98})
\item Gated DeltaNet 1.3B: \nolinkurl{linear-moe-hub/Gated-Deltanet-1.3B} (\texttt{87107937})
\end{itemize}
Key and value dimensions are 128 for DeltaNet and 256 for Gated DeltaNet. Text is cut into windows of 6144 tokens. The recurrence is our own implementation with the released weights.

\textbf{Running product.} The task is the group $S_3$; memories have 1024 numbers, and accuracy is per token. The learned code book has 8 codes for the 6 states and holds 8192 further numbers, shared by all texts; they count as weights, and all modules of this test have about $35{,}500$ weights in total, or about $27{,}000$ with Gated DeltaNet. Training uses AdamW with batches of 64 texts, whose length grows from 2 to 60 updates over 1000 steps, at learning rate $0.003$. The tuned unmodified memory and the one with longer texts, of up to 240 updates, use $0.012$. The snapping recipe was chosen among about 15, six of the rival versions among three each, the plain memory among more.

\section{What a second AI model checked}\label{app:ai}
``A second AI model'' means a separate session of an AI model, possibly the same model that helped with the work. It was given the claims, the proofs and the files, and worked mostly with its own code. No outside person has checked the results. In this way all proofs were re-derived and the statements tested numerically on random cases; the simulation of \cref{fig:width} was repeated; the entries of \cref{tab:public} were traced or recomputed from saved outputs; and the running-product results of the first set of models were recomputed. For the second set, a second AI model recomputed only some of the reported counts from our saved outputs, and nothing was run again: those of the unmodified memory with longer training texts, and the number of models still above $0.90$ at $16{,}000$ updates with the Gated DeltaProduct memory. The $0.45$, the $2500$ and the Gated DeltaNet results rest on our own runs only. The preliminary tests on many facts mentioned under Limits are not reported here.

\end{document}